\documentclass[journal]{IEEEtran}

\usepackage[utf8]{inputenc}
\usepackage{cite}
\usepackage{graphicx}
\usepackage[caption=false,font=footnotesize]{subfig}
\usepackage{color,soul}
\usepackage{textgreek}
\usepackage{booktabs,array}
\usepackage{hyperref}

\begin{document}

\title{Assessing Embodiment of an Ankle Exoskeleton: Can Wearable Robotic Assistance Preserve Agency?}
\author{Paula~Ferreira~González, Iván Ortiz, Andr\'es Chavarrias, Giovanni Corvini, \\Juan C Moreno, David Rodriguez-Cianca, and Pablo~Lanillos*
\thanks{PFG, AC, DRC and PL are with the Neuro AI and Robotics Group, Cajal Neuroscience Center, Consejo Superior de Investigaciones Científicas (CSIC), Madrid, Spain. *Corresponding author: p.lanillos@csic.es}
\thanks{IO, GC and JCM are with the Biorobotics Group, Centre for Automation and Robotics, Consejo Superior de Investigaciones Científicas (CSIC), Madrid, Spain.}
\thanks{This work has been partially supported by the DeepSelf project, Deutsche Forschungsgemeinschaft (DFG) under the Priority Programme 'The Active Self' (SPP 2134), grant number 467045002. DRC was supported by the Momentum CSIC Programme, funded by the European Union – NextGenerationEU. This work was supported by funding from the ERA-NET NEURON joint transnational call 2024 (project REWIRING), funded through the Spanish Agencia Estatal de Investigación (AEI) under the Proyectos de Colaboración Internacional call PCI2025 (Grant/Reference No. PCI2025-163178).} 
}

\maketitle

\begin{abstract}

Wearable robots assist movement and support motor rehabilitation. Their effectiveness depends not only on mechanical performance but on how naturally users perceive and integrate the device into their own body, a phenomenon known as embodiment. Despite the relevance of embodiment, and while this phenomenon has been widely studied in humans, assessing it in assistive devices remains open, and no standardized framework exists to assess it objectively in exoskeletons. Here, we describe an experimental paradigm to assess embodiment, i.e., agency and body ownership, in lower-limb exoskeletons. To this end, we evaluated a prototype ankle exoskeleton on healthy subjects across four control modes (Active, Passive, Assistive, Resistive), spanning different levels of voluntary participation and robotic intervention. The proposed experimental paradigm combines implicit measures, Temporal Binding as an agency-related metric and Joint Position Matching as a sensorimotor performance metric, with subjective measures via Likert-scale ratings of the sense of agency and body ownership. Results show that Assistive control may preserve implicit agency comparable to self-generated movements (Active condition), indicating that robotic assistance could be integrated into the sensorimotor loop without disrupting the sense of agency. However, increased subjective agency in Resistive control with a lower temporal-binding effect suggests different embodiment effects between the user's implicit and explicit experience, which should be considered depending on the application. These findings provide a first step toward a systematic assessment of embodiment in exoskeletons, with implications for designing devices that are more intuitive, effective and better accepted by users.

\end{abstract}


\section{Introduction}
Wearable robotics (WRs), and exoskeletons in particular, have become a promising tool to address motor disabilities, which represent a major healthcare and socioeconomic challenge, thanks to their potential to assist movement and promote motor recovery~\cite{molteniExoskeletonEndEffectorRobots2018}. Interestingly, these robots have recently reached able-bodied users and the general public in applications such as walking or running assistance~\cite{slade_personalizing_2022}. These robots are physically coupled to the user's body and share the generation of movement with it \cite{dollarLowerExtremityExoskeletons2008}. This continuous interaction makes coordination between the user's motor intention, the robotic assistance and sensory feedback essential, since small temporal, spatial or proprioceptive mismatches can alter the perception of movement \cite{molteniExoskeletonEndEffectorRobots2018}. Therefore, the user's perception of the assistance should be included among the design parameters, not only mechanical ones \cite{hybartEmbodimentRoboticLowerLimb2023b}.

Within this view, understanding how the device is integrated into the user's sensorimotor system and body schema and image~\cite{bekrater-bodmannFactorsAssociatedProsthesis2021} becomes paramount for fluent and practical use of the wearable robot. Hence, objectively assessing whether a user embodies an exoskeleton and how different interaction levels with the robotic device influence embodiment can improve WRs' hardware and control mechanism design. Furthermore, understanding embodiment in WRs addresses a fundamental pillar of volitional control~\cite{sartori2026volitional}, which is the capacity of the users to control the device that is extending their body, coupling intentions with outcomes.

Although embodiment has been extensively studied in cognitive neuroscience \cite{maravitaToolsBodySchema2004}, and mainly through subjective measures in prosthetics, its evaluation in lower-limb exoskeletons remains unexplored~\cite{hybartEmbodimentRoboticLowerLimb2023b}. Crucially, there is not yet a standardized experimental framework to assess it robustly and objectively, combining implicit measures, based on behavioral effects observed in experimental tasks, and explicit measures, based on questionnaires about the user's subjective experience. 

Here, we address this gap by $i)$ proposing an experimental paradigm that combines implicit and explicit measures to assess embodiment during interaction with an ankle exoskeleton and $ii)$ analyzing how the device's assistance and resistance modulate agency and body ownership, providing knowledge that can inform the design of future exoskeletons depending on the targeted application.

Embodiment is a multidimensional phenomenon whose two main dimensions are agency, understood as the perception of controlling one's own actions and being the conscious author of their consequences, and body ownership, the perception that one's own body, its parts, and its movements belong to oneself \cite{mooreIntentionalBindingSense2012,tsakirisMyBodyBrain2010}. Both are present in natural body movement \cite{gallagher2000philosophical}. Thus, if they are preserved during the use of an exoskeleton, this could indicate that the user is integrating the device into their body schema, by extending their body~\cite{maravitaToolsBodySchema2004} or by integrating the device dynamics within the sensorimotor loop. Moreover, being able to assess embodiment in assistive devices and wearable robots, does not only allow us to investigate unconscious and conscious integration of the device in our brain, but we can use this evaluation to investigate further critical questions, such as which type of control enhances embodiment and how embodiment (or any aspect of embodiment) improves motor rehabilitation.

\section{Materials and Methods}

\subsection{Participants}
A total of 17 physically able participants with no motor pathologies completed the experimental protocol using the RehAnkle ankle exoskeleton (10 women, 7 men; mean age 22.9 years, SD = 2.1; range 21-28 years). No participant had relevant prior experience with exoskeletons. The study was approved by the CSIC Research Ethics Committee (ref. MMT24-CINC-01), and all participants signed informed consent.

\subsection{Wearable robot and Control Modes}
\begin{figure}[t!]
    \centering
    \includegraphics[width=\columnwidth]{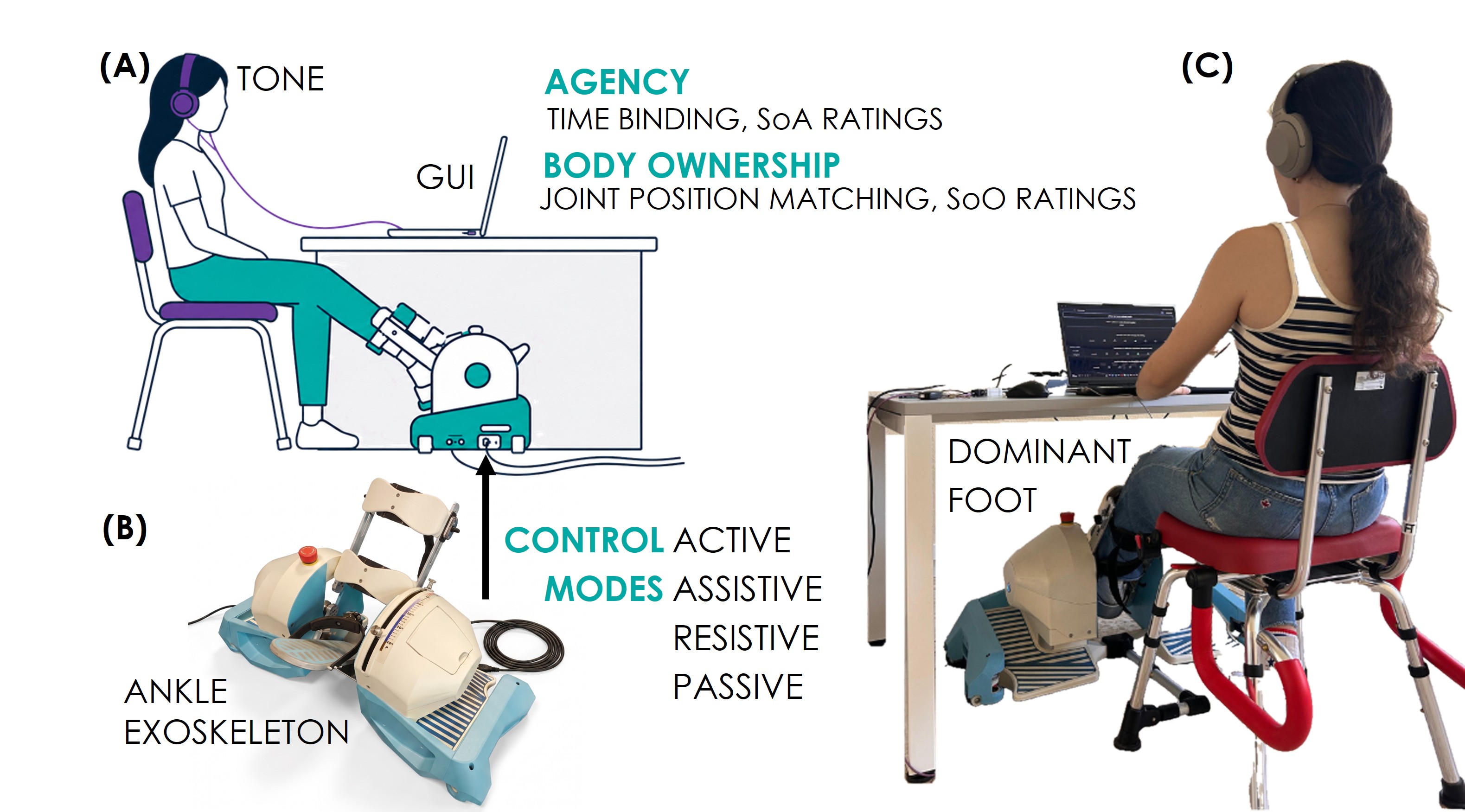}
    \caption{Experimental setup. (A) Experiment Schematic, where the user receives information from the laptop and interacts with the ankle exoskeleton in three phases: 1) familiarization, 2) agency, where we take implicit measures of Temporal Binding (TB) and explicit measures of SoA, and 3) body-ownership, where we take implicit measures of JPM as sensorimotor performance and explicit measures of SoO. The headphones deliver the outcome tone for the TB metrics. (B) RehAnkle 1-DOF exoskeleton, an assistive device prototype from Technaid. It drives, assists, resists or follows the ankle movement depending on the controller condition: Active, corresponding to voluntary movement and the exoskeleton in a transparent-like controller where gravity and friction are compensated; Assistive, where the onset is voluntary, and the exoskeleton adds assistive torque to complete the movement; Resistive, where the robot opposes user movement; and Passive, where the robot performs the movement, and the user is passive. (C) Real setup: the participant wears the RehAnkle exoskeleton on their dominant foot and uses a graphical interface displaying the tasks and their instructions (e.g., temporal estimation for TB and trajectories for JPM).}
    \label{fig:setup}
\end{figure}
We used a 1-degree-of-freedom ankle exoskeleton for dorsiflexion-plantarflexion movements. This exoskeleton is a prototype developed by the Technaid company for rehabilitation purposes. By combining its assistance and stiffness parameters, four control modes were defined to represent different levels of voluntary participation and user-robot interaction and constitute the experimental conditions: Active (transparent-like control, friction and gravity compensated), Passive (100\% assistance and stiffness, trajectory performed by the robot), Assistive (50\% assistance / 50\% stiffness, the user initiates the movement and the device assists the movement) and Resistive (30\% assistance / 35\% stiffness, the device opposes the movement through an impedance controller pulling the ankle toward the start position). During the tasks, the participant remained seated with the dominant foot secured to the exoskeleton and hidden under the table to avoid direct visual feedback (Fig.~\ref{fig:setup}).

\subsection{Experimental Protocol}
Grounded in the embodiment literature, our proposed experimental protocol combines two complementary behavioral tasks: 1) an Action-Outcome binding task, where we evaluated the TB to assess the level of sensorimotor integration of the device as a proxy for agency and the Sense of Agency (SoA) with subjective ratings, and 2) a following task, implementing a Joint Position Matching task, to assess sensorimotor performance as a related measure of device integration and ownership, and the Sense of Body-Ownership (SoO) through subjective ratings. In each session, both tasks were performed under the four control modes (Active, Assistive, Resistive, and Passive) in 18 randomized blocks, each containing one trial of every control mode in random order, yielding 18 trials per condition. Before the experiments, participants were informed that the two protocols had a familiarization phase. Furthermore, they were instructed that at the TB experiment, after reaching the desired angle, there would be a sound, and at the JPM experiment, they should follow the reference trajectory that appears on the screen.

\begin{figure}[hbtp!]
    \centering
    \includegraphics[width=1\columnwidth]{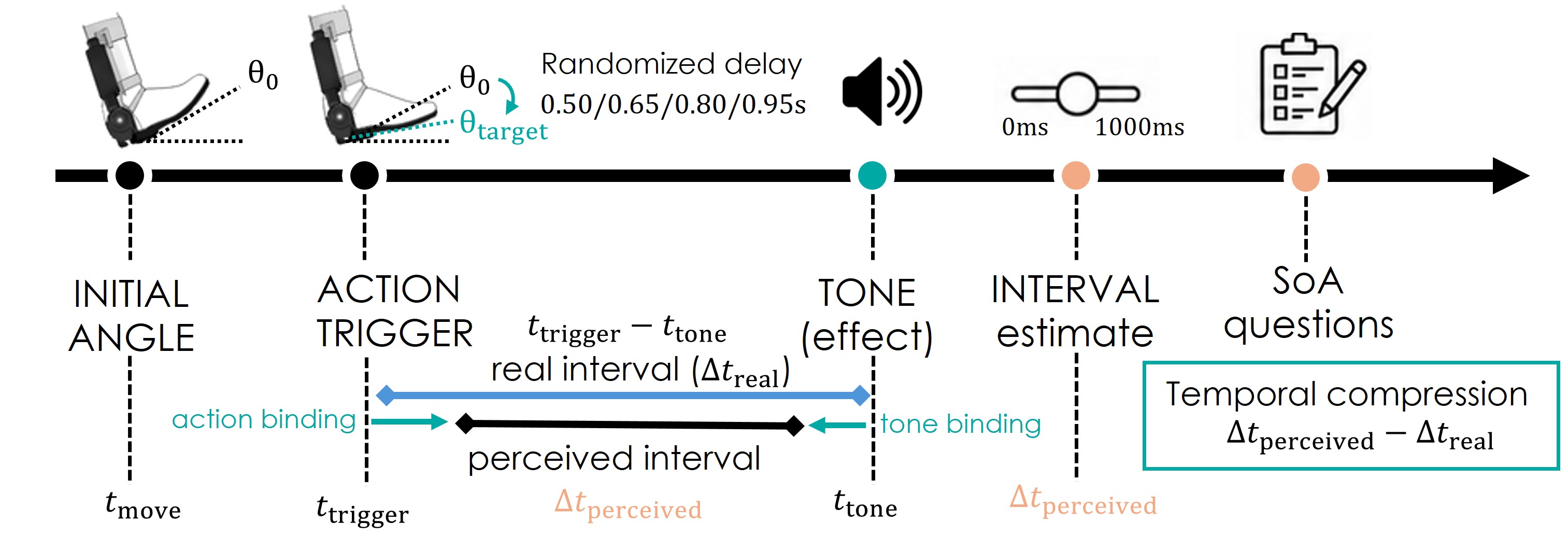}
    \caption{Agency protocol for WR assistance, including implicit TB and explicit SoA questions. In the Active, Assistive and Resistive conditions, the user initiates the movement at $t_{move}$ and in Passive, the robot initiates it. When the target angle $\theta_{target}$ is reached $t_{trigger}$ the exoskeleton abruptly stops producing a button-like press event. Then a tone is presented $t_{tone}$ with a randomized delay within the subset ($0.5, 0.65, 0.80, 0.95$s); the actual delay, including the measured tone latency, was used to compute $\Delta t_{real}$. Afterwards, the user is asked to estimate the interval duration from 0 to 1000 ms. Finally, the SoA questions are presented using the Likert scale. Temporal binding is expected to compress the perceived action-tone interval, with stronger compression for self-generated actions. Temporal compression is computed as: $TC = \Delta t_{perceived} - \Delta t_{real}$.}
    \label{fig:tb}
\end{figure}

\begin{figure}[tb]
    \centering
    \includegraphics[width=1\columnwidth]{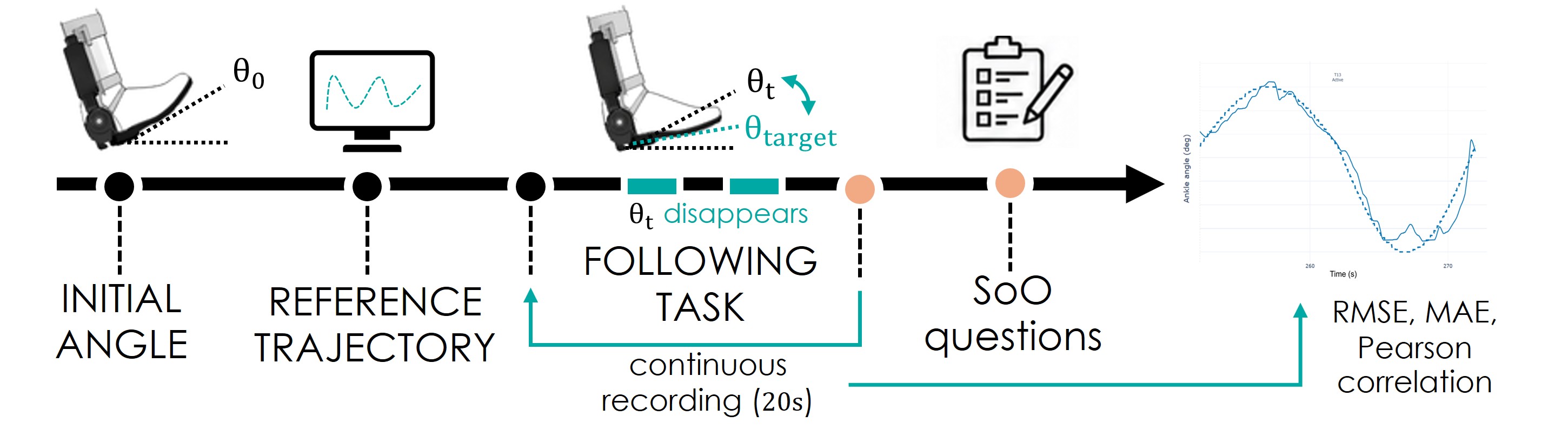}
    \caption{Body ownership protocol for WR assistance, including the implicit JPM as sensorimotor performance and the explicit SoO questions. First, the initial angle is recorded, then the trajectory reference $\theta_{target}$ is shown, and the participant executes a trajectory-following task for 20 s. The user's real angle $\theta_t$ is intermittently hidden to force proprioceptive estimation. Finally, subjective ratings are collected ($t_{rating}$). Given the $\theta_t$ and $\theta_{target}$ MAE, RMSE and correlation are computed.}
    \label{fig:jpm}
\end{figure}

\begin{enumerate}
    \item \textit{Agency protocol: Action-Outcome binding task.} The classical active-passive paradigm \cite{haggardVoluntaryActionConscious2002} was adapted for a participant using an ankle exoskeleton. As an implicit metric we used the Temporal Binding (TB). At the beginning of each trial, the exoskeleton brought the ankle to a fixed, slightly dorsiflexed start position (about $35^\circ$) in all conditions, from which the participant (or the robot, in the Passive condition) pushed it down (plantarflexion) to the target angle ($\theta_{target}$=$12$-$19^\circ$ randomized). In the Passive condition, the robot started the movement once the ankle had reached the initial angle after the participant moved on to the next trial. The participant moved the ankle to a target angle and, after a randomized interval (0.50-0.95 s), an auditory tone was presented; the participant then estimated the perceived interval between both events using a visual slider \cite{engbert2008who} (Fig.~\ref{fig:tb}). The difference between the estimated and the real interval defined temporal compression, used as an implicit measure of agency. The real interval was measured on every trial from the synchronized recordings rather than taken from the programmed delay. The measured tone latency added on average 18ms to the programmed delay (per-participant mean range 2-83ms) and was similar across conditions (Active 18ms, Assistive 18ms, Resistive 18ms, Passive 19ms), so actual intervals ranged from 0.50 to 1.04s. Ankle angle, angular velocity and interaction torque were recorded by the exoskeleton at 100~Hz and aligned with the task events for each participant. In each trial, we also recorded and computed the movement duration, peak angular velocity, and mean and peak interaction torque. The movement was recorded from the moment the ankle left the start position to the moment it reached its final position.
    Additionally, after each trial, the participant answered three questions directly in the experimental interface, each rated on a 7-point Likert scale (1 = not at all, 7 = completely): \textit{``I felt that I caused the tone" }(explicit sense of agency over the outcome), \textit{``To what extent did you feel that you controlled the movement?"} (explicit sense of agency over the movement) and \textit{``How confident are you in your answer?"} (confidence in the interval estimate). These explicit judgments complement the implicit TB measure, since explicit and implicit indicators of agency do not necessarily converge, and the confidence rating could assess how reliable each temporal estimate is. Responses were automatically stored together with the rest of the variables.

    \item \textit{Body ownership: Following task.} A Joint Position Matching (JPM) paradigm, based on proprioceptive angle-reproduction experiments \cite{johnsonWeakRelationshipAnkle2025}, was adapted to evaluate user-device performance. For 20s the participant followed with the ankle a sinusoidal reference trajectory displayed on screen (Fig.~\ref{fig:jpm}), centered at a footplate angle of $30^\circ$ (angles measured relative to the footplate parallel to the ground, with dorsiflexion positive), with an amplitude of $\pm 35^\circ$. An ankle position indicator showing the position of the participant within the reference trajectory, appeared intermittently to promote proprioception. From the synchronized trajectories (LSL, 100 Hz), the mean absolute error (MAE), the root mean square error (RMSE) and the Pearson correlation with the reference were computed. As the explicit measure (subjective experience in body ownership), after each trial, the participant rated on the same 7-point Likert scale: \textit{``The movement felt like my own movement"} and \textit{``How confident are you in your answer?"} (confidence in the reported sense of body ownership). These ratings relate the implicit metric,  performance, to the subjective experience of the exoskeleton-assisted movement as self-generated, and allow examining whether higher tracking accuracy is associated with a stronger sense of ownership. 
\end{enumerate}

\subsection{Experimental Interface}
An experimental software layer (Python, PyQt6) was developed on top of the RehAnkle's existing control framework \cite{zotero-item-293}. This layer automatically manages the trial sequence, the randomization of conditions, the presentation of stimuli and instructions, and the synchronized acquisition of telemetry, responses and questions, without manual intervention by the experimenter during the protocol.

\subsection{Statistical Analysis}
\label{sec:stats}

\subsubsection{Primary analysis} Parametric variables (i.e., temporal compression, MAE, RMSE and correlation) were analyzed using repeated-measures ANOVA, with Greenhouse-Geisser correction when the sphericity assumption was violated (Mauchly's test) and post-hoc comparisons with Holm correction. To run the ANOVA, test variables were computed per subject and condition, i.e., averaging their trial values per condition. Subjective ratings, being non-parametric in nature, were analyzed with the Friedman test, with Durbin-Conover post-hoc comparisons. The significance level was set at $\alpha$ = 0.05 for all tests.

\subsubsection{Secondary analysis} 
For the agency experiment, and because the tone delays were not equally represented within each participant and condition, temporal compression was additionally analyzed with a linear mixed-effects model including condition, the actual action-tone delay (mean-centered) and their interaction as fixed effects, and condition-specific random effects per participant with an unstructured covariance, which, like the Greenhouse-Geisser-corrected ANOVA, does not assume sphericity. The model was fitted on single trials ($17$ participants $\times$ $4$ conditions $\times$ $18$ trials $= 1224$ trials; no trials were excluded) using restricted maximum likelihood. Condition effects were tested with Wald tests, and pairwise contrasts at the mean delay were Holm-corrected ($df = 16$, i.e., $N-1$, as a conservative approximation). The equivalence of Active and Assistive was assessed with two one-sided tests (TOST), with the Active-Passive difference as the smallest effect size of interest. Because this margin was derived from the present data, it was used as an exploratory benchmark of the Active-Passive effect. We also report the equivalence against a conventional medium effect size ($d_z = \pm 0.5$). Furthermore, to double-check that movement kinematics differences among conditions did not affect TB results, movement duration, peak velocity, and interaction torque were compared across conditions with the same repeated-measures ANOVA, with the movement duration or peak velocity as a covariate inside the mixed model (See appendix~\ref{app:kinematics}). 

For the body-ownership experiment, we evaluated the relation between tracking performance and ownership using repeated-measures correlations~\cite{bakdash2017repeated} between trial RMSE and ownership ratings, computed within participants and conditions. 
The analysis was performed with Python 3.11.14 (statsmodels~\cite{seabold2010statsmodels}) and Jamovi 2.6.44.0~\cite{JamoviOpenStatistical}.

\section{Results}
\label{sec:results}
Both implicit measures (TB and JPM) and explicit measures (subjective ratings) were statistically assessed to determine the level of embodiment, both of agency and of body ownership, during use of the exoskeleton depending on the control condition: Active, Assistive, Resistive and Passive. Data for each participant's trial can be found at \url{https://github.com/neuro-ai-robotics/embodied-exo}.

\subsection{Assistance preserves temporal compression}

\begin{table}[hbtp!]
\centering
\caption{Mean values of temporal compression and perceived agency in each experimental condition, and temporal compression adjusted for the action-tone delay.}
\label{tab:tbresults}
\footnotesize
\setlength{\tabcolsep}{3.5pt}
\begin{tabular}{@{}lccc@{}}
\toprule
\textbf{Condition} & \textbf{\shortstack{Temporal\\compression (s)}} & \textbf{\shortstack{Delay-adjusted\\compression (s)}} & \textbf{\shortstack{Subjective\\rating (1-7)}} \\
\midrule
Active    & $-0.253 \pm 0.147$ & $-0.248 \pm 0.033$ & $3.94 \pm 1.33$ \\
Assistive  & $-0.230 \pm 0.097$ & $-0.230 \pm 0.022$ & $4.60 \pm 1.03$ \\
Resistive  & $-0.164 \pm 0.109$ & $-0.172 \pm 0.025$ & $5.39 \pm 1.21$ \\
Passive   & $-0.137 \pm 0.147$ & $-0.135 \pm 0.032$ & $1.94 \pm 0.95$ \\
\bottomrule
\multicolumn{4}{@{}p{\columnwidth}@{}}{\footnotesize Temporal compression and ratings: mean $\pm$ SD across participants. Delay-adjusted compression: trial-level mixed-model estimate at the mean action-tone delay (0.749~s) $\pm$ SE.}
\end{tabular}
\end{table}

\begin{figure}[hbtp!]
    \centering
    \includegraphics[width=\columnwidth]{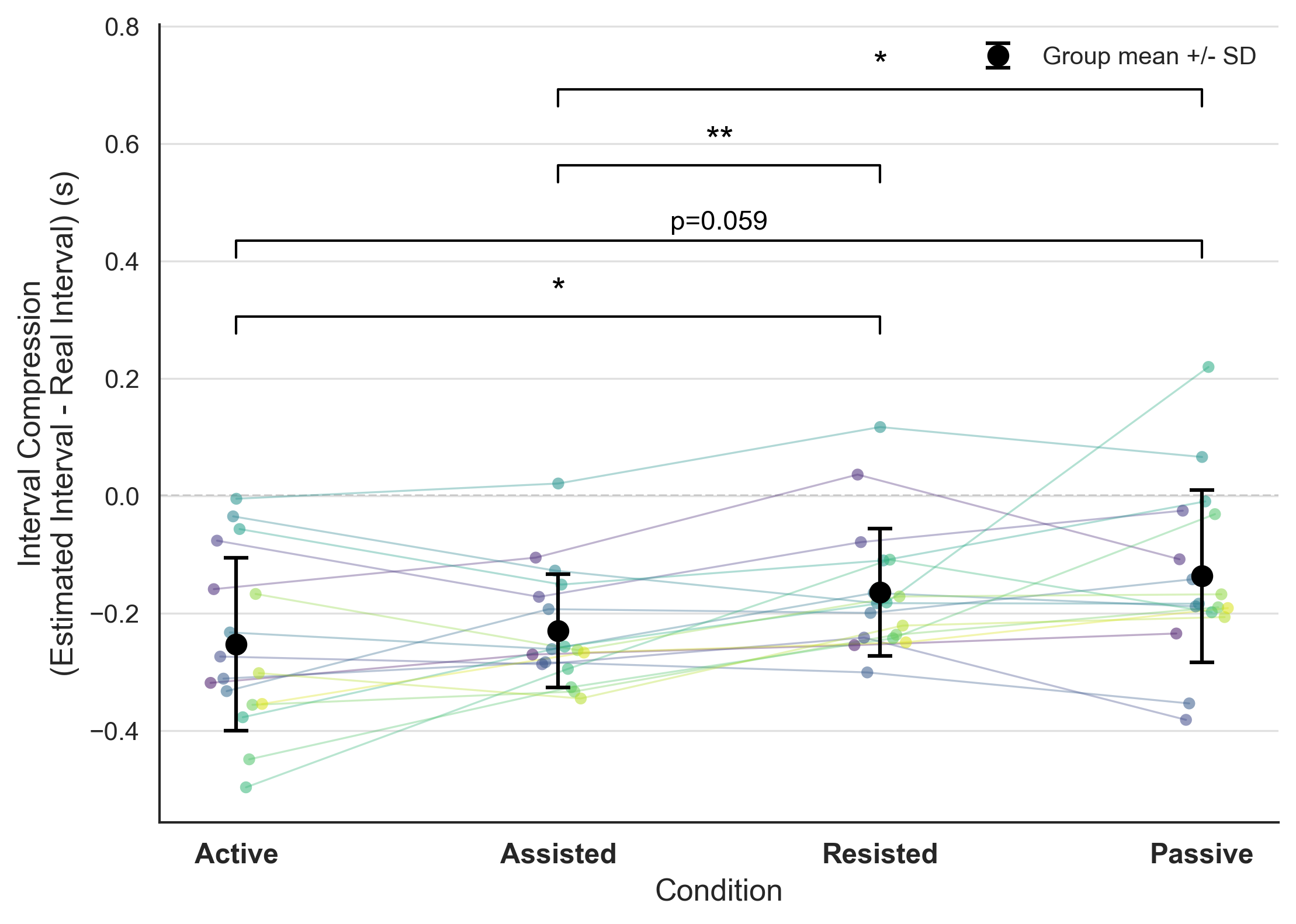}
    \caption{Temporal compression by condition (participant means). Black circles indicate group mean $\pm$ standard deviation, and colored lines indicate the individual trajectory of each participant across conditions (mean for each condition and participant).}
    \label{fig:compression}
\end{figure}

In the agency experiment, the implicit measure TB measures temporal compression: more negative values indicate a stronger perceived binding between action and effect. The primary statistical analysis found differences between conditions ($F(1.71,27.34) = 6.31$, $p = 0.008$, $\eta^2_p = 0.283$), as shown in Table~\ref{tab:tbresults} and Fig.~\ref{fig:compression}. Post-hoc analyses revealed significant differences between Active and Resistive ($p = 0.040$), and between Assistive and Resistive ($p = 0.003$) and Passive ($p = 0.049$), with no differences between Active and Assistive ($p = 0.640$). Active and Passive showed a near-significant difference ($p=0.059$). 

Thus, this primary analysis indicates that Active and Assistive conditions may produce similar TB, suggesting that robotic assistance did not detectably reduce implicit agency and that the brain may integrate the Assistive movement as if it were self-generated, favoring natural coordination between user and exoskeleton.

\begin{figure}[hbtp!]
    \centering
    \includegraphics[width=\columnwidth]{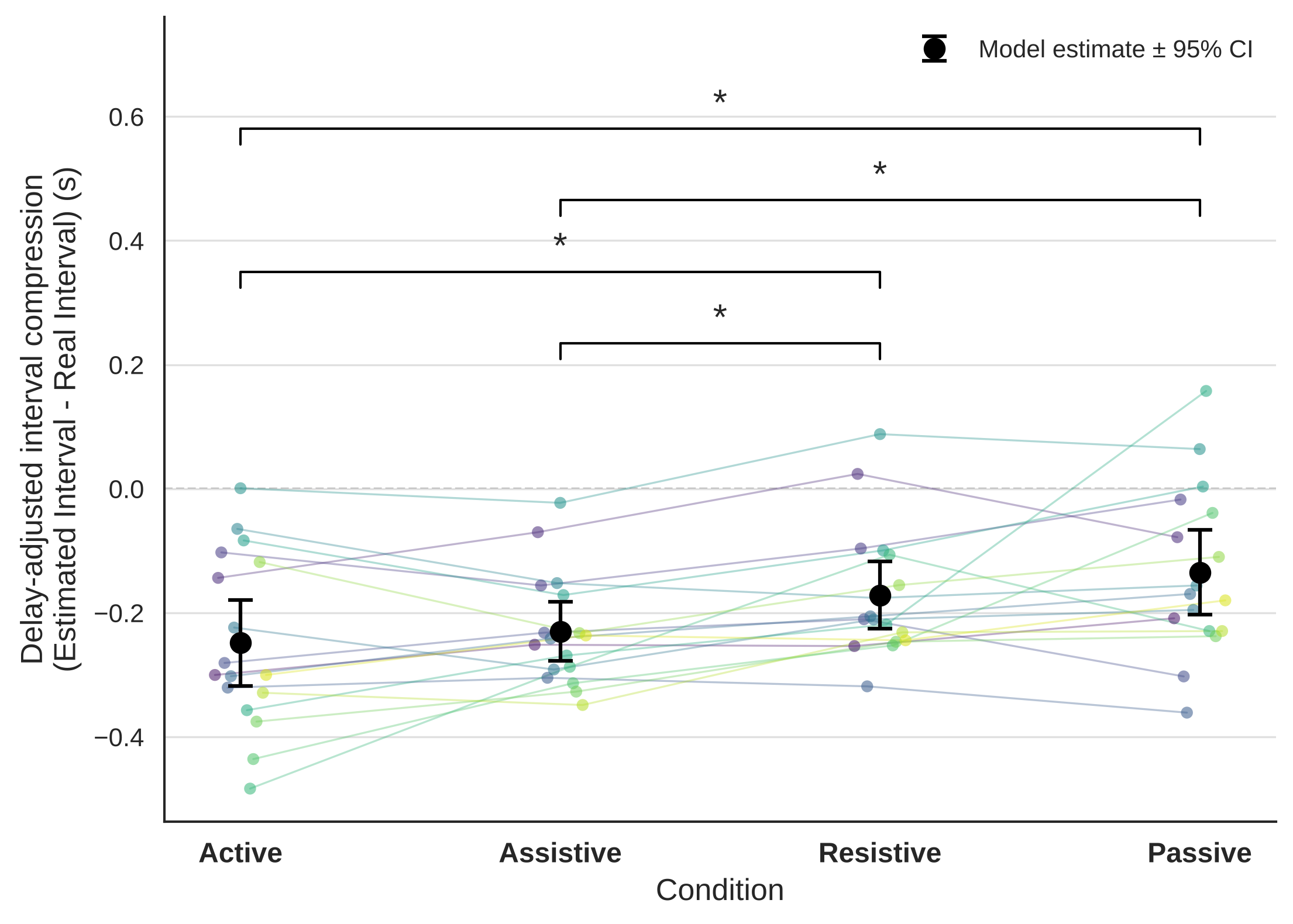}
    \caption{Temporal compression by condition with the mixed model accounting for the delays as a covariate. Black circles indicate group means with 95\% confidence intervals, and colored lines indicate each participant's mean, shifted to the mean delay using that condition's delay slope from the model, i.e., each participant now reflects the same delay.}
    \label{fig:mixedmodel}
\end{figure}

The secondary statistical analysis accounted for the delay as a covariate to check the impact of unbalanced types of delays (Table~\ref{tab:tbresults}, delay-adjusted column). Adjusting for delay, as shown in Fig.~\ref{fig:mixedmodel}, the condition effect remained significant ($\chi^2(3) = 19.2$, $p < 0.001$) and reproduced the main findings of the primary ANOVA (based on the mean per participant and condition). The pairwise contrasts were similar to the ANOVA, with the Active-Passive contrast now reaching significance: Active vs.\ Resistive ($p = 0.029$), Active vs.\ Passive ($p = 0.025$), Assistive vs.\ Resistive ($p = 0.025$) and Assistive vs.\ Passive ($p = 0.025$), with \textbf{no differences between Active and Assistive} ($p_{raw} = 0.412$) or between Resistive and Passive ($p_{raw} = 0.240$; both $p = 0.48$ after Holm correction). The Active-Assistive difference was $-0.018$~s (90\% CI $[-0.056, 0.020]$~s), and both modes were statistically equivalent within the Active-Passive effect ($\pm 0.114$~s; TOST $p < 0.001$). However, equivalence could not be established for a medium effect size ($d_z = \pm 0.5$, i.e., $\pm 0.046$~s; TOST $p = 0.113$), so smaller differences between Active and Assistive cannot be excluded with the current sample size. As is typical of interval estimation, temporal compression increased with the delay (central tendency; $-0.43$~s per second of delay, $p < 0.001$), without interacting with the control condition ($\chi^2(3) = 3.99$, $p = 0.26$).\footnote{Because the response slider ranged from 0 to 1000~ms and the actual interval exceeded 1~s in 57 trials, the mixed model was refitted excluding these trials and responses at the ceiling (1136 of 1224 trials retained). Results were unchanged: condition effect $\chi^2(3) = 20.8$, $p < 0.001$; Active vs.\ Resistive $p = 0.024$, Active vs.\ Passive $p = 0.017$, Assistive vs.\ Resistive $p = 0.023$, Assistive vs.\ Passive $p = 0.017$, Active vs.\ Assistive $p = 0.39$ (Holm-corrected); Active and Assistive remained equivalent within the Active-Passive effect (TOST $p < 0.001$).}

Another interesting secondary analysis is whether different movements and interactions (e.g., in Resistive the interaction was longer) affect TB. (See Appendix~\ref{app:kinematics}, Table~\ref{tab:kinematics}). Movements toward the target lasted $0.79 \pm 0.58$~s in Active, $1.27 \pm 0.20$~s in Assistive, $2.65 \pm 0.82$~s in Resistive and $1.31 \pm 0.13$~s in Passive ($F(1.80,28.84) = 59.1$, $p < 0.001$), and the mean interaction torque was $1.0 \pm 0.4$~N\,m in Active and $9.6 \pm 1.1$~N\,m in Resistive. These differences did not account for temporal compression: Assistive and Passive movements had similar durations ($p = 0.47$) but differed in temporal compression; Active and Assistive movements differed in duration ($p = 0.002$) but not in temporal compression, and adding movement duration or peak velocity to the mixed model left the condition effects unchanged (Appendix~\ref{app:kinematics}).

\begin{figure}[tb]
    \centering
    \includegraphics[width=\columnwidth]{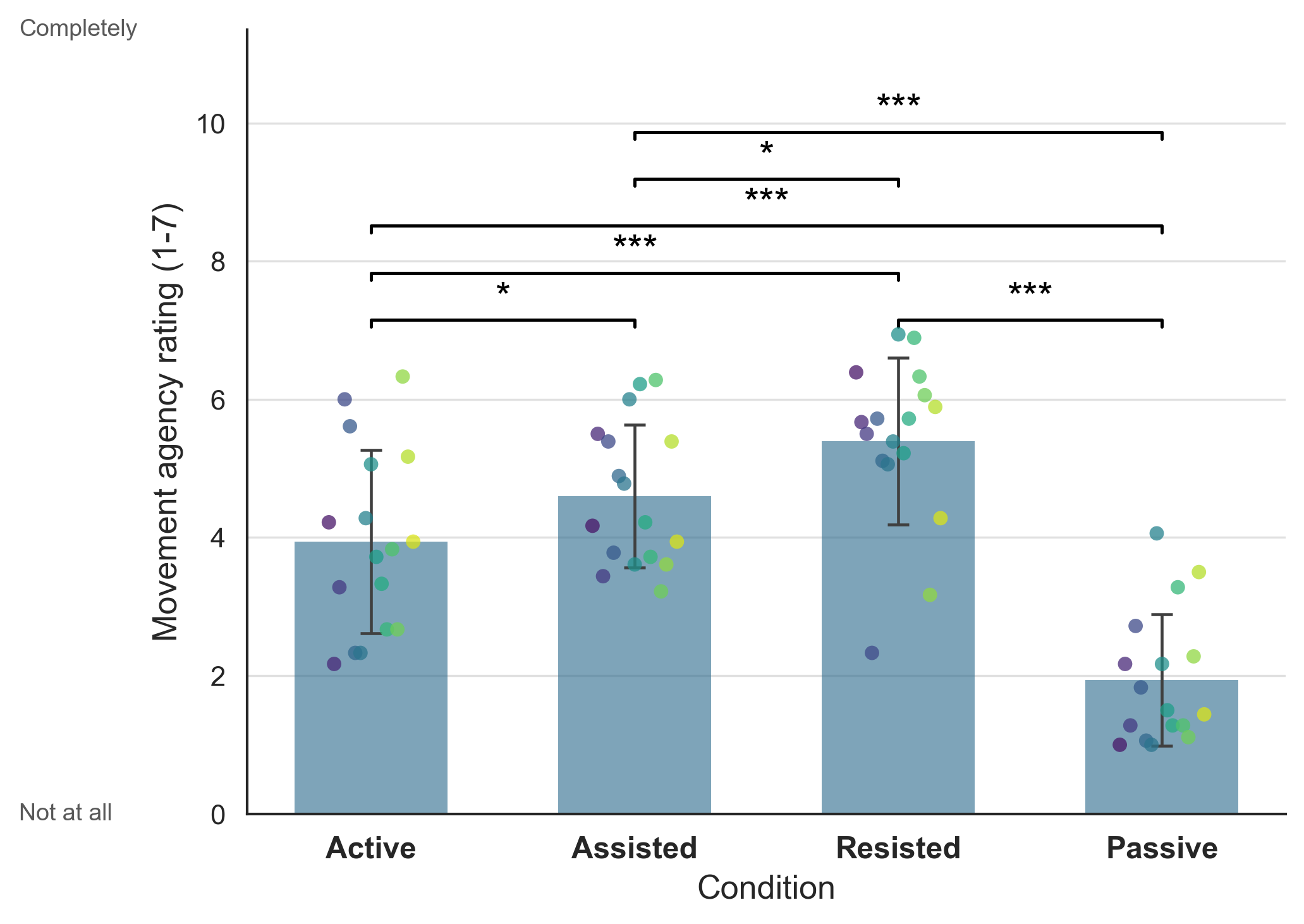}
    \caption{Subjective rating of agency over the movement by experimental condition. Each point represents a participant; bars show mean $\pm$ standard deviation.}
    \label{fig:agency}
\end{figure}

Subjective ratings of agency over the movement, collected in this same task, instead showed a different pattern (Fig.~\ref{fig:agency}). First, Assistive obtained slightly higher ratings than Active ($p = 0.043$), and second, Resistive was the highest in subjective ratings ($\chi^2(3) = 33.1$, $p < 0.001$), while having the second-lowest implicit temporal compression, close to the Passive condition (Table~\ref{tab:tbresults}). This difference may imply that implicit and explicit agency capture distinct aspects of motor experience. The user's conscious experience can vary independently of the sensorimotor predictive process. This dissociation could be relevant in rehabilitation, where active engagement is thought to support recovery~\cite{lotze2003motor}.

Ratings of agency over the tone (``I felt that I caused the tone'') also differed among conditions ($\chi^2(3) = 19.6$, $p < 0.001$, $W = 0.38$), but only because they were lower in Passive ($3.24 \pm 1.55$) than in the other modes ($4.27$-$4.49$; all $p < 0.001$), which did not differ from each other (all $p \geq 0.46$). Besides, confidence in the interval estimates did not differ among conditions ($\chi^2(3) = 4.5$, $p = 0.21$). 

\subsection{Following well is not owning}
\begin{figure}[hbtp!]
    \centering
    \includegraphics[width=\columnwidth]{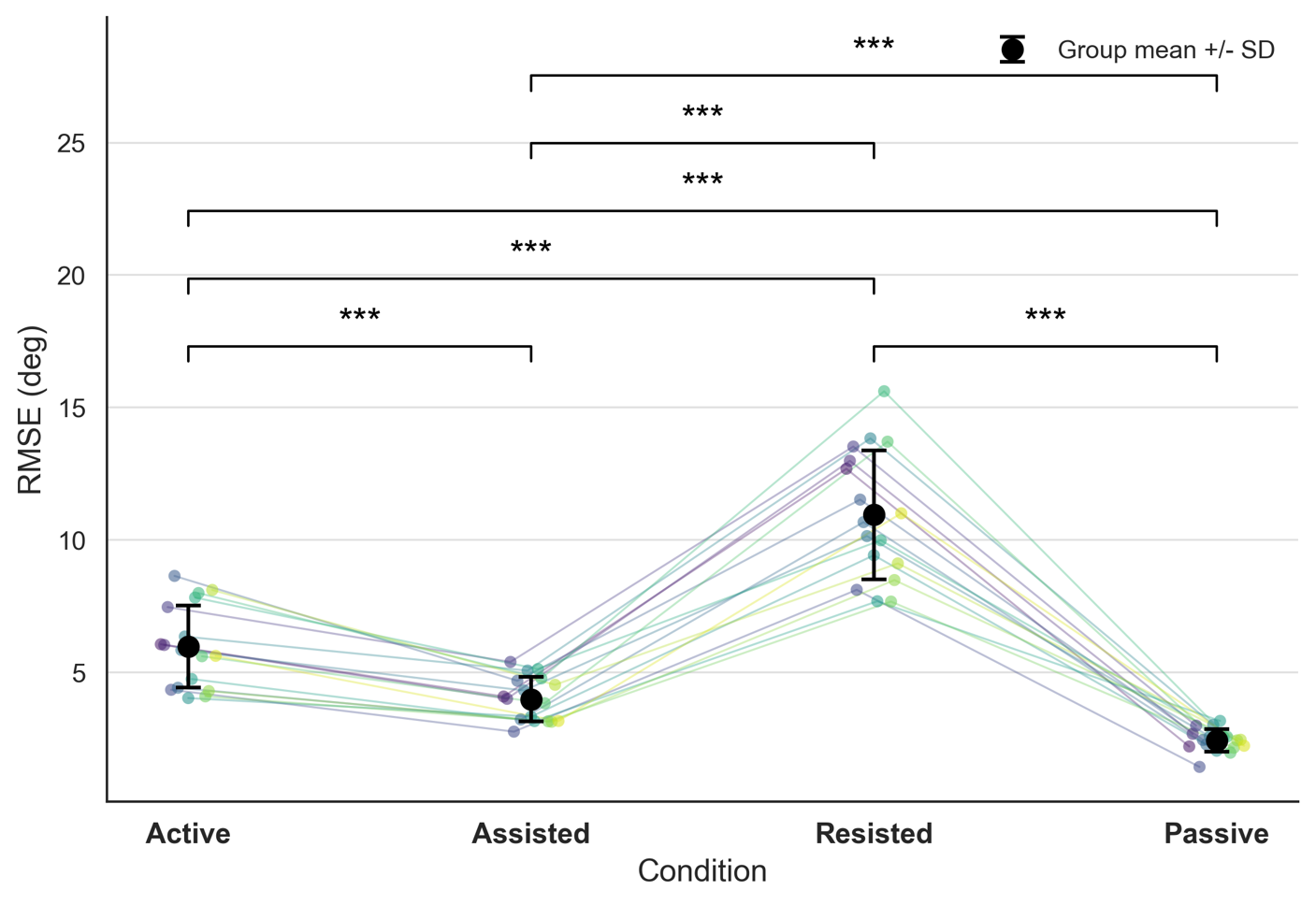}
    \caption{Joint Position Matching (JPM) tracking error (RMSE) per condition. Black circles indicate group mean $\pm$ standard deviation, and colored lines indicate the individual trajectory of each participant across conditions.}
    \label{fig:JPM}
\end{figure}

In the following task, shown in Fig.~\ref{fig:JPM}, the results showed a consistent pattern: the Passive condition presented the lowest tracking error and the highest correlation with the reference (in Passive, the error reflects the controller), followed by Assistive and Active, while Resistive showed the worst tracking efficiency. These differences across conditions were significant both for the mean absolute error (MAE: $F(1.53,24.41) = 142.4$, $p < 0.001$, $\eta^2_p = 0.899$) and the root mean square error (RMSE: $F(1.61,25.70) = 161.2$, $p < 0.001$, $\eta^2_p = 0.910$) and for the correlation with the reference trajectory ($F(1.82,29.19) = 51.5$, $p < 0.001$, $\eta^2_p = 0.763$), with significant post-hoc comparisons between all pairs of conditions ($p<0.001$). These results may be associated with the efficacy of each of the device's control modes in following the reference trajectory, rather than with the user's proprioceptive perception. 

\begin{figure}[hbtp!]
    \centering
    \includegraphics[width=\columnwidth]{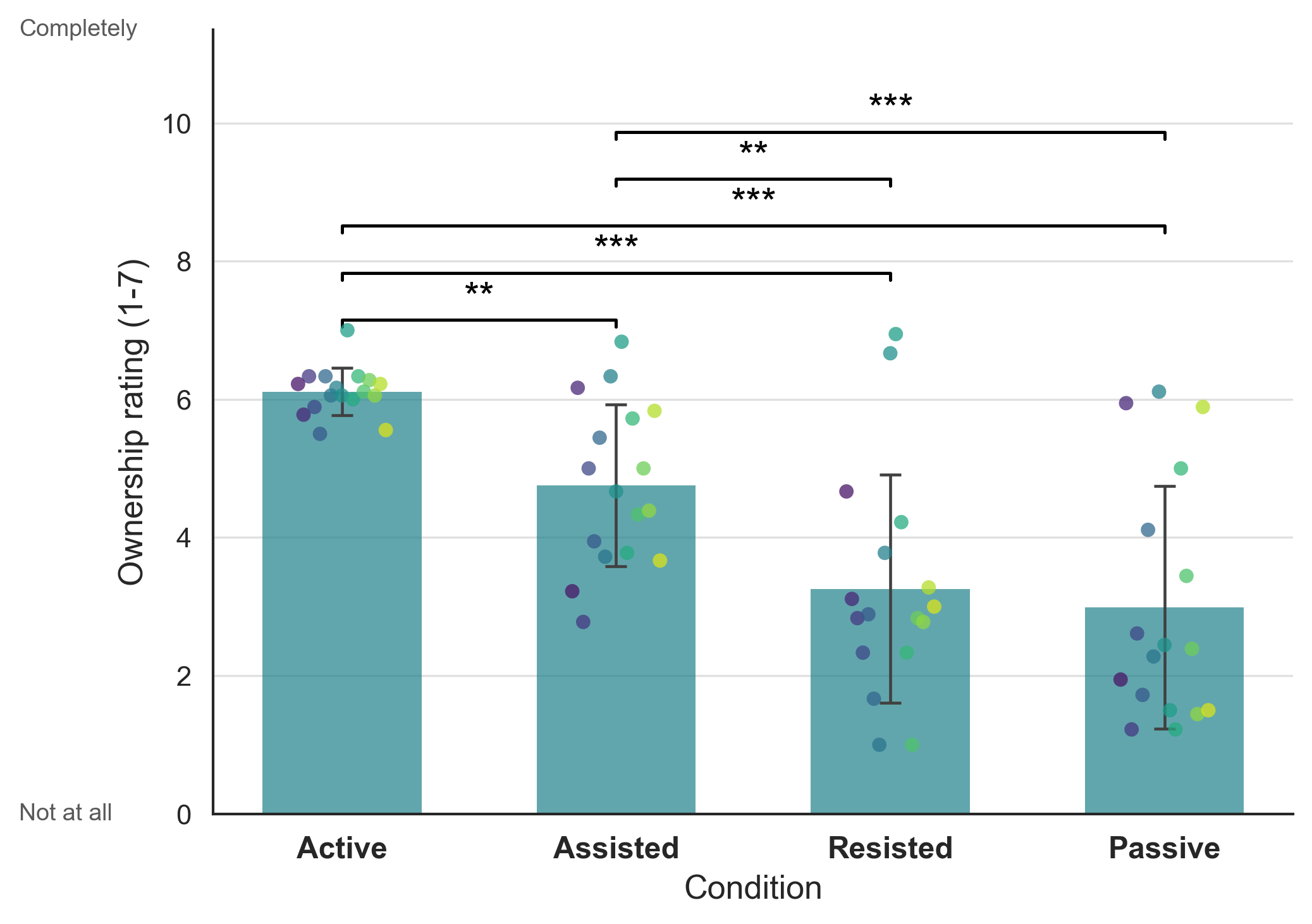}
    \caption{Subjective rating of body ownership over the movement by experimental condition. Each point represents a participant; bars show mean $\pm$ standard deviation.}
    \label{fig:ownership}
\end{figure}

The subjective ratings, in contrast, showed a pattern different from that of the implicit measure and different from the one obtained in the sense-of-agency task ($\chi^2(3) = 29.4$, $p < 0.001$, $W = 0.58$), as shown in Fig.~\ref{fig:ownership}: Active obtained the highest ratings ($6.11 \pm 0.34$), followed by Assistive ($4.75 \pm 1.17$; $p = 0.002$ vs.\ Active), with no significant differences between Resistive ($3.25 \pm 1.65$) and Passive ($2.99 \pm 1.76$; $p = 0.327$). Ratings showed the highest body ownership in the Active and Assistive conditions. Thus, assistance of an exoskeleton may be integrated into the bodily experience of movement while reducing, but not abolishing, the sense of body ownership. However, the statistical difference between the means and the high spread of the ownership ratings in the Assistive condition may reflect that the user is not fully integrating the device in the body schema, probably due to lack of personalization and exoskeleton usage difficulty---for instance, due to unexpected friction. Confidence in the ownership ratings did not differ significantly among conditions ($\chi^2(3) = 7.5$, $p = 0.058$). 

As a secondary analysis, and to test whether tracking performance was related to the sense of ownership, we computed repeated-measures correlations ($r_{rm}$)~\cite{bakdash2017repeated} between trial RMSE and ownership ratings within each participant and condition. Trials with lower tracking error were rated as slightly more owned ($r_{rm} = -0.14$, $p < 0.001$), an effect that was strongest in the Assistive condition ($r_{rm} = -0.32$, $p < 0.001$), present in the Resistive ($r_{rm} = -0.17$, $p = 0.004$) and Passive conditions ($r_{rm} = -0.20$, $p < 0.001$), and absent in the Active condition ($r_{rm} = -0.07$, $p = 0.26$). In contrast, participants' mean tracking accuracy did not predict their mean ownership ratings in any condition (Spearman $|\rho| \leq 0.20$, all $p > 0.4$).

\section{Discussion}

We proposed and applied an experimental paradigm to assess agency and body ownership while users operate an ankle exoskeleton under four control modes, combining implicit (TB, JPM) and explicit (SoA and SoO ratings) measures. Results indicate three main findings: 1) Assistive control preserved temporal compression at the level of unassisted voluntary movement, whereas resistive and passive control reduced it; 2) implicit and explicit agency were dissociated: the Resistive mode produced the highest subjective agency but one of the weakest binding effects; 3) tracking accuracy did not imply ownership, but the Assistive condition achieved a good trade-off between accuracy and ownership rating. Together, these results support the view that embodiment of a wearable robot is multidimensional~\cite{gallagher2000philosophical,tsakiris2007agency,hybartEmbodimentRoboticLowerLimb2023b}, and that its components can be modulated independently through the controller. 

\begin{figure*}[!hbtp]
  \centering
  \subfloat[Agency]{%
    \includegraphics[width=0.48\textwidth]{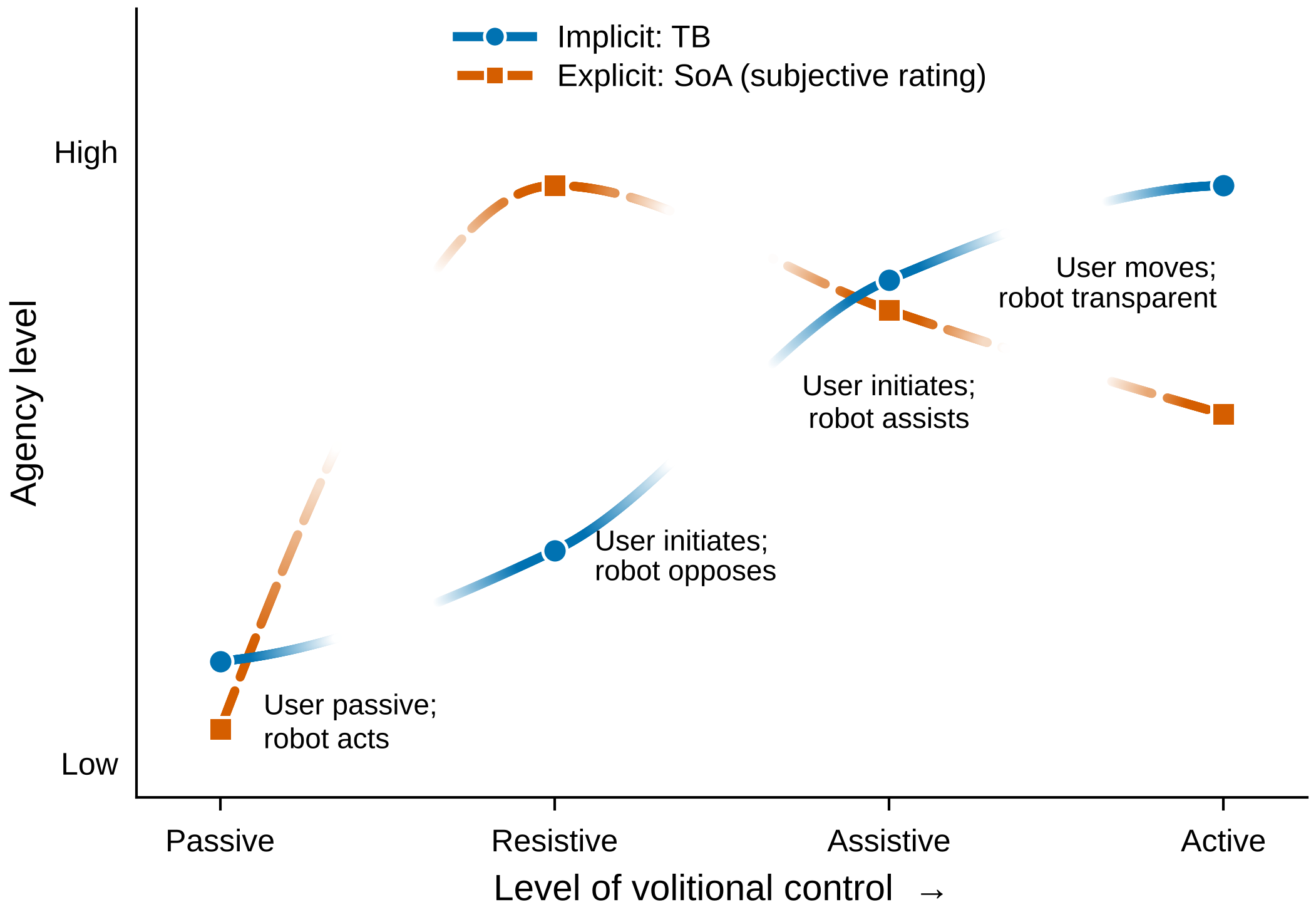}%
    \label{fig:concept_agency}}%
  \hfill
  \subfloat[Body ownership]{%
    \includegraphics[width=0.48\textwidth]{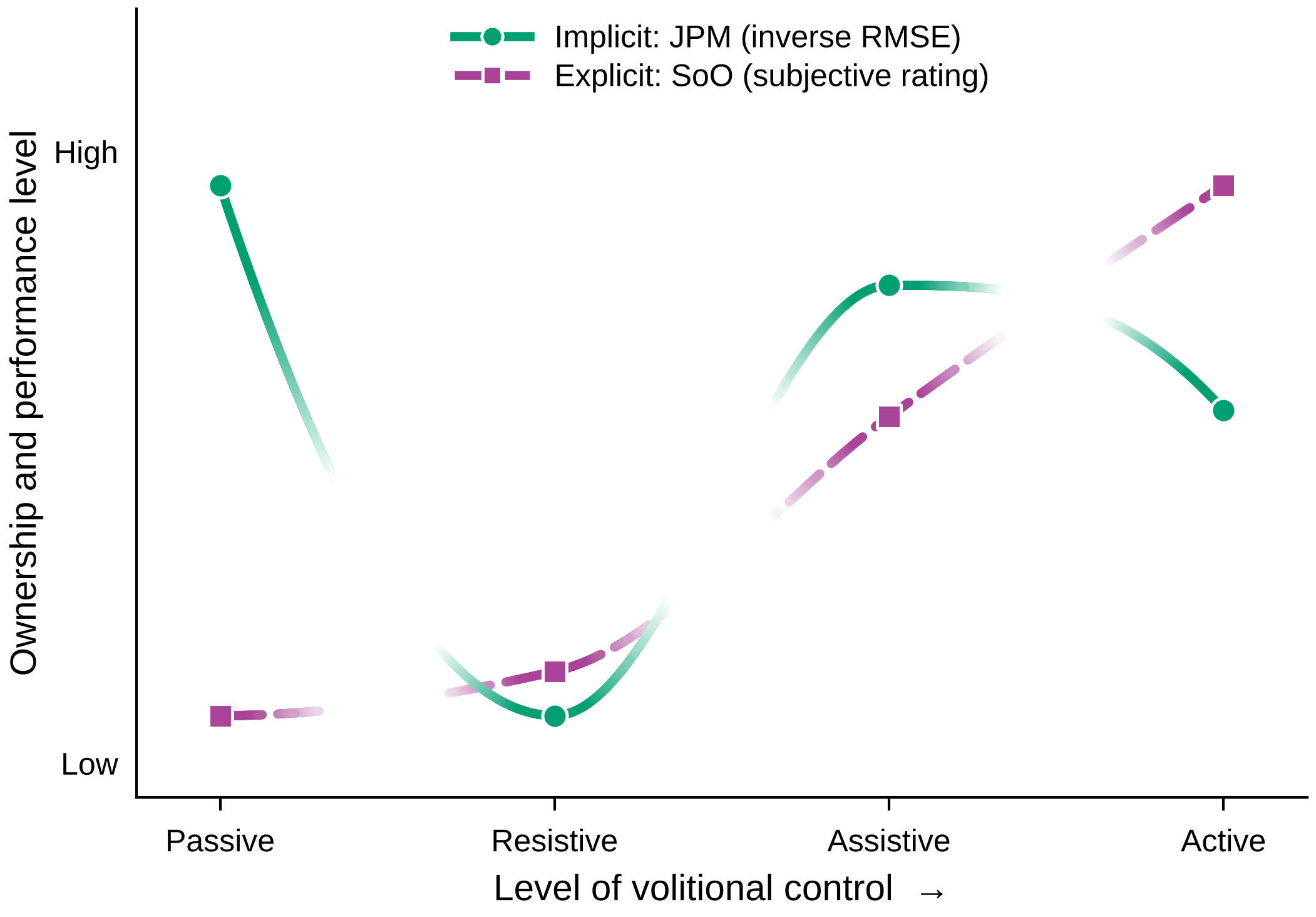}%
    \label{fig:concept_ownership}}%
  \caption{Conceptual relationship between the level of embodiment and volitional control using the four control modes in the evaluation (Passive, Resistive, Assistive, Active). (a)~Implicit agency (temporal binding) and explicit agency (subjective rating). (b)~Joint Position Matching tracking accuracy (inverse RMSE) and subjective body-ownership rating. Curves are drawn through the condition means, each
  measure min-max rescaled to a common range: vertical positions are comparable within but not between curves. Lines are drawn only around the measured conditions; the ordering of the modes along the volitional-control axis is conceptual.}
  \label{fig:summarydiscussion}
\end{figure*}

Figure \ref{fig:summarydiscussion} summarizes the results by showing the conceptual relation between the controller type and the level of agency and body ownership given the evaluated measures, whether implicit or explicit. All curves are drawn through the controller condition means and each measure is rescaled to be visually comparable. Thus, vertical positions are comparable within but not between curves. The curves fade between conditions because the four conditions only sample a subset of controllers. Agency level (Fig.~\ref{fig:concept_agency}) increases as voluntary control increases according to the implicit measure (TB), achieving its maximum when the user moves and the robot is transparent-like (Active condition). Still, Assistive mode obtains a strong level of agency. However, subjective experience (SoA) obtains stronger ratings when the user initiates and the robot opposes movement (Resistive condition). When the user initiates and the robot assists, the level of agency provided by both TB and SoA is high. Body-ownership level (Fig.~\ref{fig:concept_ownership}) was investigated with the JPM as an implicit performance metric and SoO as subjective experience. As the controller becomes more volitional, SoO increases, achieving its maximum when the user moves and the robot is transparent-like (Active condition). On the other hand, performance (the inverse RMSE of the JPM paradigm) is low at the Resistive condition and high at the Passive (user is passive and the robot moves) and Assistive conditions.
 
\subsection{Assistive devices as body extensions}
 
Temporal compression did not differ between the Active and Assistive modes (mean $-0.253$s vs.\ $-0.230$s), while it was weaker in the Resistive ($-0.164$~s) and Passive ($-0.137$~s) modes. In the Assistive condition, the user initiates the movement, and the exoskeleton assists it. Therefore, the efferent signal and the prediction of its sensory consequences remained the user's. These results suggest that, under these conditions, the additional robotic torque may be absorbed into the sensorimotor loop without disrupting the action-outcome binding. Figure~\ref{fig:summarydiscussion} summarizes this conclusion as Assistive condition shows high agency level at both implicit (TB) and explicit (SoA) measures. Furthermore, it increases performance while maintaining some level of SoO. Other literature studies have also shown binding increases when control is progressively handed over to the user from an automated process~\cite{berberian2012automation}, which corresponds to our Passive mode. These results are also consistent with the proposal that assistive devices that follow the shape and motion of the limbs are particularly good candidates for being incorporated into the body representation~\cite{pazzaglia2016embodiment}, in the same way that practiced tools extend the body schema and peripersonal space~\cite{iriki1996coding,maravitaToolsBodySchema2004,martel2016tool}. Besides, previous studies have shown that performance improvement could be attributed to self-realized actions, even when participants know they are being helped~\cite{wen2015sense,inoue2017sense}. Here, this held only when the user was in control of the movement.
 
However, two caveats should be carefully taken into account in the objective interpretation of the results. First, the interpretation of stronger TB (greater compression) as a higher sense of agency is controversial. Binding-like effects can arise from multisensory causal binding without intentional action~\cite{suzuki2019intentional} and from temporal grouping of events that belong to the same trial episode~\cite{gutzeit2023intentional}. 
In this sense, the Passive condition tries to mitigate causal binding~\cite{suzuki2019intentional} since the tone remained causally contingent on the (robot-generated) movement and should act as a control condition. 
Importantly, the Active-Passive contrast only approached significance in the primary ANOVA analysis ($p=0.059$), but became significant once delays were accounted for ($p = 0.025$). Together with the Resistive and Passive contrasts, this is consistent with Active and Assistive sharing a low-level component of agency~\cite{synofzik2008beyond} that is reduced when the robot opposes or replaces the user's movement. However, the Active-Passive difference, the classical signature of intentional binding, was modest and should be confirmed in a larger sample. Second, we used the JPM user's performance as a proxy for ownership, but this metric does not directly measure body ownership. While the experimental protocol tries to mitigate this by hiding the user's real exoskeleton angle, intermittently forcing proprioceptive-driven estimation, other metrics, such as perceptual and active drifts~\cite{lanillos2021active}, could provide a stronger relation to body ownership experience. JPM may be more informative in people with sensorimotor impairments. In any case, embodiment of the robotic device, i.e., body extension, may not be necessary for its successful use~\cite{makin2017neurocognitive}. Our data show that assistance does not break implicit agency in healthy users with intact sensorimotor function, and we speculate that this may be harder when afferent feedback is impaired, or there is a motor disorder, as in spinal cord injury or stroke, particularly when artificial sensory feedback is used to elicit embodiment, as with prosthetic devices~\cite{shokur2016assimilation,rognini2019multisensory}. But, if sensory information that comes from the user allows some kind of volitional assistive control, we expect to preserve agency similarly to these results.
 
\subsection{Volitional control level and embodiment}
 
The four control modes cover different levels of user volitional control, from fully voluntary (Active) to fully robot-driven (Passive), passing through Assistive and Resistive control. 
This is directly relevant to volitional control of wearable robots, i.e., the capacity of the user to command the device so that its output couples intentions with outcomes~\cite{sartori2026volitional}.
Figure~\ref{fig:summarydiscussion} describes this relationship split into agency and body ownership dimensions.

Our Assistive mode is a simple form of user-initiated and user-cooperative control~\cite{riener2005patient,marchal2009review}: the onset is voluntary and the robot provides assistance to reach the target (by increasing the torque). Controllers that scale assistance continuously with the user's own drive, such as proportional myoelectric control~\cite{ferris2006improved,gordon2007learning} or EMG-driven neuromechanical models~\cite{durandau2019voluntary}, keep the user's intention in the loop throughout the movement rather than only at onset, and should therefore preserve, or even strengthen, implicit agency. The same question arises for brain-computer-interface control, where the sense of agency over device-generated movements has also been studied~\cite{serino2022sense}. The proposed paradigm provides a way to compare such controllers under a common psychophysical evaluation, complementary to the mechanical and metabolic criteria normally used to tune assistance~\cite{zhang2017human}. Importantly, we can also use the proposed paradigm to evaluate embodiment when using more advanced controllers, such as model-predictive control or reinforcement learning approaches~\cite{chavarrias2025adaptive}.
 
From a rehabilitation perspective, preserving the user's voluntary drive is not only about user experience. Motor learning and neuroplasticity depend on active rather than passively imposed movement~\cite{lotze2003motor}, and fully assistive robots can promote ``slacking'', a reduction of the user's own effort~\cite{marchal2009review,emken2007human}. A controller that maintains implicit agency while providing assistance, as in Assistive control mode, could be a reasonable target for assist-as-needed strategies.
 
\subsection{Effort and subjective experience}
 
The Resistive mode produced the highest subjective agency ($5.39 \pm 1.21$) but weaker temporal compression than Active and Assistive. Although counterintuitive, this dissociation is in line with other related literature. Physical and mental effort may reduce intentional binding~\cite{howard2016physical}, whereas exerting effort or cognitive control may increase explicit agency judgments~\cite{minohara2016strength,vandenbussche2020effect}, especially when other cues about the action-outcome relationship are unreliable~\cite{minohara2016strength}. 
On the other hand, in the Resistive condition, the sensation of pushing against the device and the longer interaction may be a salient cue of authorship that can raise the conscious judgment, while the lower-level prediction underlying binding is disturbed. Thus, the user may be integrating predictive and contextual cues (felt effort) retrospectively~\cite{synofzik2008beyond,moore2012sense}.

Active condition received lower ratings ($3.94 \pm 1.33$) than the Assistive mode ($4.60 \pm 1.03$). A potential reason is that residual resistance of the transparent-like mode could make the movement feel less controlled and inform the explicit judgment, while keeping TB high. In any case, implicit and explicit agency measures are often uncorrelated~\cite{dewey2014implicit,saito2015discrepancy}, so explicit ratings alone cannot be used to monitor the sensorimotor integration of a device. Depending on the application, our results can inform the needed controller. For instance, in assistance for able-bodied users, a transparent or assistive mode may be preferable, whereas in neurorehabilitation, where active engagement may drive recovery~\cite{lotze2003motor}, a moderate resistance that raises the patient's sense of control may be desirable even at some cost in implicit binding, although this remains to be tested in clinical populations.
 
\subsection{Performance vs. ownership}
 
The JPM task revealed that the mode that tracked the reference best (Passive) was rated as the least owned, while the best-owned mode (Active, $6.11 \pm 0.34$) tracked worse. Tracking accuracy in this task largely reflects the controller's ability to follow the trajectory rather than the user's proprioceptive acuity. Thus, performing a movement well and experiencing it as one's own are shown to be distinct. Ownership ratings followed the degree of voluntary contribution (Active $>$ Assistive $>$ Resistive $\approx$ Passive), in line with the moving rubber-hand literature, where ownership and agency can be dissociated, but voluntary movement strengthens both~\cite{kalckert2012moving,tsakiris2007agency,caspar2015relationship}. The large spread of ownership ratings in the Assistive mode suggests the integration of the device is not uniform across users, possibly because the assistance was not personalized and because of interaction artifacts such as friction. Because the ownership question asked how self-generated the movement felt, it partly overlaps with agency; future versions should separate the two with validated items~\cite{longo2008what} or with embodiment scales developed for prostheses~\cite{bekraterbodmann2020perceptual,zbinden2022prosthetic}. Interestingly, ownership ratings were modestly higher when tracking was more accurate, particularly in the assistive condition. While this needs further investigation, it could suggest that the quality of the human-robot movement at each instant may contribute to experiencing it as one's own, even though overall tracking ability does not.
 
\subsection{Toward even more objective and ecologically valid metrics}
 
The sample size ($N=17$) could be increased, and testing how embodiment evolves with practice has not been addressed, as shown for wearable augmentation devices, whose use changed body representation over days of training~\cite{kieliba2021robotic}. %
Moreover, the paradigm's sensitivity in clinical populations and its convergence with validated questionnaires~\cite{longo2008what} and proprioceptive drift should be assessed before it can be considered a standardized tool. 
Particularly, the JPM task can be complemented by measures of position sense that do not depend on the controller's tracking performance, for example, perceptual (or proprioceptive) and active drifts~\cite{proske2012proprioceptive, lanillos2021active}, produced by the exoskeleton extension or by visual manipulation. Alternatively, spatial-action binding effects~\cite{kirsch2016spatial} can be used to complement agency and body-ownership evaluation. 

Future work should include more implicit markers, such as sensory attenuation of self-generated feedback~\cite{blakemore1998central}. 
In particular, EEG-extracted measures, such as attenuation of the N100 component, can be used to differentiate self-generated stimuli from external stimuli~\cite{harrison2021sensory}. Thus, it provides a complementary neural marker of SoA. For instance, experimental paradigms such as \cite{martin2026artificial} can be used for extending our experimental paradigm to stepping actions toward stair-climbing. 
Finally, ecological validity requires moving from seated, single-joint movements to walking and to clinical populations, where the interaction between assistance, residual sensorimotor function and embodiment is most relevant~\cite{pazzaglia2016embodiment,shokur2016assimilation,hybartEmbodimentRoboticLowerLimb2023b}. Once validated in these settings, embodiment metrics could be included as objectives in the personalization of assistance, alongside mechanical and metabolic criteria~\cite{zhang2017human,slade_personalizing_2022}.

\section{Conclusion}
\label{sec:conclusion}
This work proposed and applied an experimental paradigm to assess embodiment during interaction with a robotic device under four control modes that modulate the level of interaction, by adapting cognitive neuroscience implicit (TB and JPM) and explicit measures (SoA and SoO questions). Empirical evaluation using this protocol showed how different levels of robotic assistance modulate agency-related behavioral responses, subjective agency, and perceived movement ownership in distinct ways.
Crucially, Assistive control, in healthy users, did not produce a detectable reduction in TB relative to voluntary movement, and although smaller differences cannot be excluded, this may imply that robotic assistance could be integrated into the sensorimotor loop. At the subjective level, agency ratings were slightly higher in the Assistive and Resistive conditions than in the Active condition, whereas ownership ratings were highest in the Active condition. Task effort (e.g., Resistive mode) further increased the SoA. This indicates dual factors at the ``low-level" or minimal agency and its subjective experience, which should be taken into account to incorporate the most appropriate control mode depending on the goal of the interaction, for instance, whether we are targeting assistance in able-bodied individuals or rehabilitation.

These findings constitute a step toward a framework for the assessment of embodiment in WRs to understand their sensorimotor integration such that the design of devices and their controllers will be more effective, more intuitive and better accepted by the user.

\appendices
\section{Movement kinematics and temporal binding}
\label{app:kinematics}

We further evaluated whether differences in movement duration, peak velocity and interaction torque between conditions could account for the TB results.

Movement duration differed among conditions ($F(1.80,28.84) = 59.1$, $p < 0.001$), with all pairwise differences significant (Holm-corrected $p \leq 0.004$) except Assistive vs.\ Passive ($p = 0.47$). Peak velocity also differed ($F(1.39,22.23) = 52.3$, $p < 0.001$): it was higher in Active than in every other mode (all $p < 0.001$), whereas Assistive, Resistive and Passive did not differ (all $p \geq 0.06$). Mean interaction torque differed as well ($F(1.84,29.46) = 296.4$, $p < 0.001$), being highest in Resistive (all $p < 0.001$), higher in Assistive than in Active ($p = 0.006$) and Passive ($p < 0.001$), and similar in Active and Passive ($p = 0.45$).

\begin{table}[htbp]
\centering
\caption{Movement toward the target in the agency task (mean $\pm$ SD across participants of each participant's trial mean).}
\label{tab:kinematics}
\footnotesize
\setlength{\tabcolsep}{2.5pt}
\begin{tabular}{@{}lcccc@{}}
\toprule
 & \textbf{Active} & \textbf{Assistive} & \textbf{Resistive} & \textbf{Passive} \\
\midrule
Duration (s) & $0.79{\pm}0.58$ & $1.27{\pm}0.20$ & $2.65{\pm}0.82$ & $1.31{\pm}0.13$ \\
Amplitude ($^\circ$) & $20.8{\pm}1.4$ & $20.1{\pm}0.8$ & $19.0{\pm}0.8$ & $20.1{\pm}1.0$ \\
Peak vel. ($^\circ$/s) & $73{\pm}28$ & $33{\pm}14$ & $28{\pm}10$ & $28{\pm}5$ \\
Mean IT (N\,m) & $1.0{\pm}0.4$ & $2.3{\pm}1.8$ & $9.6{\pm}1.1$ & $1.2{\pm}1.3$ \\
Peak IT (N\,m) & $2.5{\pm}0.6$ & $5.4{\pm}3.1$ & $16.0{\pm}1.3$ & $3.1{\pm}2.1$ \\
\bottomrule
\end{tabular}

\vspace{2pt}{\footnotesize IT: interaction torque.}
\end{table}

To test whether these differences explained the condition effects on TB, log movement duration or peak velocity was added to the trial-level mixed model as a covariate. Neither predicted temporal compression (log duration: $-0.017$~s per log unit, $p = 0.17$; peak velocity: $p = 0.68$), and the condition effects were unchanged. With movement duration in the model, the condition effect was $\chi^2(3) = 20.4$, $p < 0.001$, with Active vs.\ Resistive $p = 0.023$, Active vs.\ Passive $p = 0.018$, Assistive vs.\ Resistive $p = 0.014$, Assistive vs.\ Passive $p = 0.023$, Active vs.\ Assistive $p = 0.44$ and Resistive vs.\ Passive $p = 0.44$ (Holm-corrected). The Active-Assistive difference was $-0.031$~s (90\% CI $[-0.073, 0.011]$~s); the two modes remained equivalent within the Active-Passive effect (TOST $p < 0.001$) and within $d_z = \pm 0.8$ ($p = 0.047$), but not within $d_z = \pm 0.5$ ($p = 0.27$).

\section*{Acknowledgment}
The authors used AI (Claude, Opus 5.5, Anthropic) and Grammarly software for editing, grammar correction, and LaTeX table formatting during the preparation of this manuscript. Furthermore, AI was used to extract the kinematics from the device files and help with the secondary statistical analyses. It also aided in identifying missing literature for the Methods and Conclusion. All AI-generated content was reviewed, edited, and verified by the authors, who take full responsibility for the content of the article.

\bibliographystyle{IEEEtran}
\bibliography{emb-exo}

\end{document}